\documentclass[11pt,letterpaper]{article}
\usepackage[palette=carnegie,font=cochineal,cite=teal]{lapis}
\ifdefined\pdfsuppressptexinfo\pdfsuppressptexinfo=15\fi
\ifdefined\pdfinfoomitdate\pdfinfoomitdate=1\fi
\usepackage{tikz}
\usetikzlibrary{positioning,arrows.meta,calc,fit,backgrounds}
\newcommand{\student}{\pi_{\theta}}
\newcommand{\teacher}{\pi_{\phi}}
\newcommand{\base}{\pi_{\mathrm{base}}}
\newcommand{\refsol}{y^{\star}}
\newcommand{\prob}{x}
\newcommand{\trace}{y}
\newcommand{\hardset}{\mathcal{D}_{\mathrm{hard}}}
\newcommand{\passk}[1]{\mathrm{pass}@#1}
\newcommand{\KL}{\mathrm{KL}}
\newcommand{\Dalpha}{D_{\alpha}}
\newcommand{\E}{\mathbb{E}}
\newcommand{\qfour}{Qwen3-4B-Instruct-2507}
\newcommand{\sfttoopd}{SFT$\rightarrow$OPD}
\DeclareMathOperator*{\argmax}{arg\,max}

\definecolor{baselineteal}{HTML}{1F5A55}
\newcommand{\flagged}[1]{\textcolor{baselineteal}{#1}}
\definecolor{exbeige}{HTML}{F5F0EA}
\definecolor{exbeigerule}{HTML}{DCD5CC}
\usepackage{pifont}
\newcommand{\cmark}{\ding{51}}
\newcommand{\xmark}{\ding{55}}
\newcommand{\method}{\textsc{Jupiter}}

\newtcolorbox{answerbox}[2][]{enhanced,breakable,sharp corners,frame hidden,boxrule=0pt,colback=lapisteacher!4!white,
    borderline west={1.6pt}{0pt}{lapisteacher},left=11pt,right=10pt,top=7pt,bottom=7pt,before skip=9pt plus 2pt,after skip=11pt plus 2pt,
    before upper={\begin{list}{}{\settowidth{\labelwidth}{\bfseries #2}\setlength{\labelsep}{0.6em}\setlength{\leftmargin}{\dimexpr\labelwidth+\labelsep\relax}\setlength{\itemsep}{3pt}\setlength{\topsep}{0pt}\setlength{\partopsep}{0pt}\setlength{\parsep}{0pt}}\item[\bfseries #2]\itshape},
    after upper={\end{list}},#1}

\title{Judging the Thinking Pattern Enables Self-Distillation\texorpdfstring{\\}{} on Hard Reasoning Tasks}
\shorttitle{Judging the Thinking Pattern Enables Self-Distillation on Hard Reasoning Tasks}
\logos{\logoitem{\includegraphics[height=13pt]{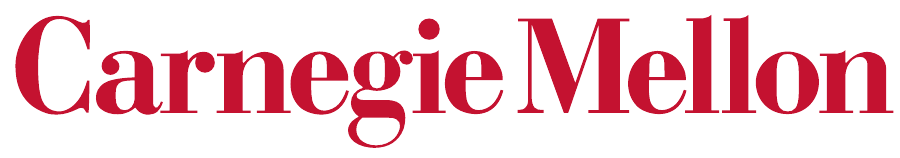}}\logosep\logoitem{\raisebox{-1.2pt}{\includegraphics[height=11.5pt]{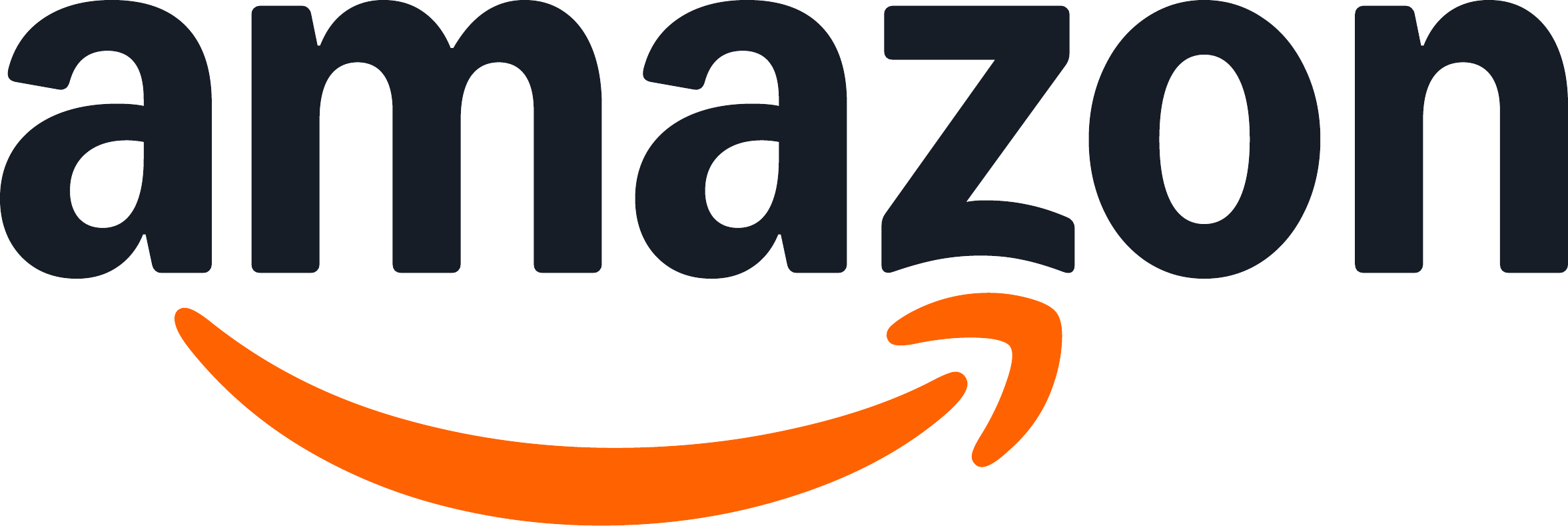}}}}
\author{Jingwu~Tang\affmark{1,2},\; Xingzhi~Guo\affmark{2},\; Chen~Henry~Wu\affmark{1},\; Zhiwei~Steven~Wu\affmark{1},\; Fei~Fang\affmark{1},\; Joo-Kyung~Kim\affmark{2}}
\affils{\affmark{1}Carnegie Mellon University\quad\affmark{2}Amazon}
\contact{Correspondence: \href{mailto:jingwutang@cmu.edu}{jingwutang@cmu.edu}}

\begin{document}
\maketitle
\suppressfloats[t]
\begin{abstract}
Self-distillation has emerged as a strong alternative to reinforcement learning with verifiable rewards (RLVR).
A self-teacher with privileged information (e.g., a reference solution) provides dense token-level supervision on hard problems where RLVR rarely receives positive reward.
In practice, however, on-policy self-distillation (on-policy SD) often fails on long chain-of-thought tasks such as mathematical reasoning.
Privileged information induces a distribution gap -- the teacher reasons very differently than the student, causing the student's reasoning to collapse.
Prior methods constrain the teacher with token-level similarity rewards, which are easily reward-hacked and fail to semantically preserve thinking patterns of the student.
To address this challenge, we introduce \textbf{\method{}}, where we use the frozen base model as a judge to reward traces that reason faithfully and match the student's own thinking pattern.
\method{} teachers produce traces that reliably improve the student's reasoning performance without reasoning collapse.
On hard reasoning problems where RLVR receives little reward signal (e.g., problems the model cannot get correct in 64 attempts), students trained from \method{} surpass GRPO, whereas on-policy SD and existing pedagogical-teacher methods cause reasoning collapse.
Notably, we find that once the self-teacher is trained in the right way, on-policy SD is not required to learn from this teacher --
supervised fine-tuning (SFT) on teacher traces becomes a strong default. Furthermore, on-policy distillation from the SFT student back into the original model mitigates the slight distribution shift SFT introduces and can outperform SFT alone on out-of-distribution benchmarks, including hard problems from a domain it was not trained on.
\end{abstract}

\section{Introduction}
\label{sec:intro}

\begin{figure}[t]
  \centering
  \includegraphics[width=\textwidth]{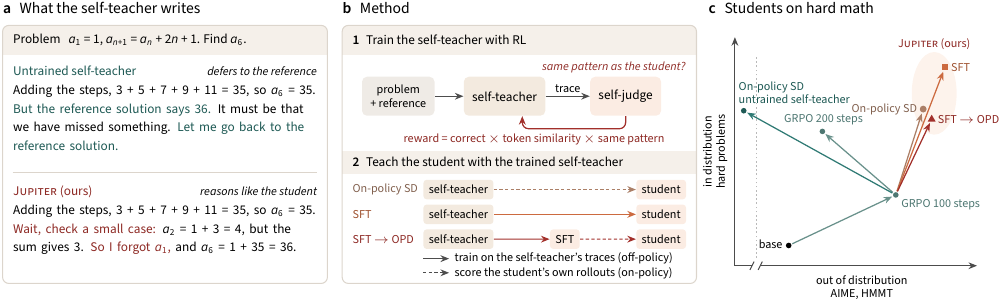}
  \caption{\textbf{\method{} trains a self-teacher to reason as the student would.}
(a)~Both teachers omit $a_1$. The untrained teacher turns to the reference for the answer, while the trained teacher checks a small case and finds the missing term.
(b)~During RL, the frozen base model judges the teacher's reasoning. The trained teacher then provides demonstrations for SFT or scores the student's rollouts.
(c)~GRPO initially improves pass@1 both in and out of distribution. After step 100, accuracy continues to rise on hard math but falls on AIME and HMMT. On-policy SD with the untrained teacher collapses out of distribution. All three \method{} students improve on both axes relative to the 100-step GRPO checkpoint.}
  \label{fig:teaser}
\end{figure}

Supervised fine-tuning (SFT) and reinforcement learning (RL) are widely used for post-training large language models (LLMs) \citep{qwen3,deepseekr1}.
SFT teaches a model new capabilities, but training on off-policy data, which can be far from the model's own distribution, can degrade performance and cause forgetting \citep{chu2025sftmemorizes,chen2025retaining}.
On-policy RL leverages samples generated by the target policy itself, improving the performance while mitigating forgetting relative to SFT \citep{chen2025retaining,shenfeld2025razor}.
However, a key drawback of RL is that it receives little reward signal on hard problems for which the model rarely samples a correct response \citep{qu2026pope,yue2025does}.

To get the best of both worlds,
an emerging line of research on self-distillation makes indirect use of external supervision, such as ground-truth answers and reference solutions, by conditioning the model on this privileged information (PI) to serve as its own teacher.
An early example is STaR \citep{zelikman2022star}, which uses the correct answer to generate rationales for SFT. More recently, on-policy self-distillation (on-policy SD) \citep{zhao2026opsd,hubotter2026sdpo,shenfeld2026sdft,penaloza2026pidistill} uses a self-teacher conditioned on privileged information to score the student's own rollouts. Because the teacher uses the same model, the premise is that it can translate off-policy data into supervision aligned with the student. In practice, however, this premise breaks down. Students trained with on-policy SD often produce shorter reasoning with less exploration, adopting an overconfident style that presupposes PI unavailable at test time \citep{kim2026whydegrade}. Consequently, on-policy SD often fails on difficult or unseen problems \citep{harne2026privileged,adhinarta2026doessd,wu2026merging}, especially on reasoning tasks and long-CoT models, at times even underperforming the initial model \citep{kaur2026rethinking}.

To mitigate these failures, recent work uses RL to train the PI-conditioned teacher before distillation so that it produces reasoning traces better suited to the student \citep{cetin2025rlt,chakraborty2026pedagogicalrl}. These methods constrain the teacher's proximity to the student only through token-level heuristics, such as the likelihood of a token under the student. However, we find that these rewards can be easily reward-hacked -- a trace can stay close to the student token by token while still reading the answer off the reference rather than reasoning faithfully. Moreover, once we can train a teacher that avoids this behavior, it is unclear if on-policy SD is still needed to learn from the teacher. This leads to the two central questions of this paper:

\begin{keyquestions}
  \kq{Q1}{How can we achieve reliable self-distillation by training a teacher conditioned on privileged information?}
  \kq{Q2}{Once such a teacher is available, is on-policy SD the best way to learn from it?}
\end{keyquestions}

For Q1, we find that controlling token-level similarity alone is insufficient. The teacher must also align with the student’s reasoning patterns at the semantic level. Specifically, it should reason toward the answer as the student would, without prematurely revealing the answer, evaluating candidate solutions against it, or explicitly citing the reference (\cref{fig:teaser}a). We therefore introduce \method{} (JUdged PrIvileged TEacheR), which uses an LLM as a judge to assess whether the PI-conditioned self-teacher maintains its natural thinking pattern after it sees the reference (\cref{fig:teaser}b). We further find that the judge does not have to use a stronger model and that the base model itself is already capable enough. On challenging math and competitive programming problems where RL receives sparse reward signals, students guided by the trained teacher show clear improvements, whereas vanilla on-policy SD degrades student performance.

For Q2, we find that on-policy SD is not the dominant choice. Once the teacher can generate correct reasoning traces that closely follow the student’s thinking patterns, standard SFT on these traces, which is the simplest form of our approach, yields strong performance (\cref{fig:teaser}c). In some settings, however, SFT still causes the student to deviate from its original distribution. SFT followed by on-policy distillation back into the original model (\sfttoopd{}) is then an effective way to improve out-of-distribution performance and even the accuracy on hard problems from a domain it was not trained on (\cref{sec:results:transfer}). This approach corrects the original model on its own rollouts, achieving more stable training than directly fine-tuning it on the teacher’s traces.

Our contributions are as follows.
\begin{itemize}
  \item We show that self-distillation fails because the PI-conditioned teacher’s reasoning patterns differ substantially from those of the model solving the problem directly. Consequently, the teacher’s token-level predictions fail to provide the student with a useful gradient signal. Existing approaches that train the teacher with token-level rewards fail to address this underlying mismatch. (\S\ref{sec:why}).
  \item We introduce \method{}, which uses the frozen base model as a judge to train the PI-conditioned teacher to stay correct while following the student's thinking pattern at the semantic level. On hard reasoning tasks where RL and vanilla on-policy SD underperform, \method{} makes downstream self-distillation work stably (\S\ref{sec:method} and \S\ref{sec:results}).
  \item We show that on-policy SD is not the most effective downstream algorithm. Plain SFT suffices when the teacher can provide learnable traces, and \sfttoopd{} mitigates the distribution shift that SFT can introduce when the teacher's traces are not fully within the student's distribution (\S\ref{sec:results:downstream}).
\end{itemize}

\section{Preliminaries}
\label{sec:prelim}

\paragraph{Notation} We denote a language model with parameters $\theta$ by $\student$, and let $\base=\pi_{\theta_0}$ denote the base model we start from. Each training instance $\prob\sim\mathcal{D}$ comes with privileged information $c$ that is not available at test time. In this paper, $c$ is a reference solution $\refsol$, namely a worked solution for math problems and the official editorial with an accepted program for coding problems. A response $\trace\sim\student(\cdot\mid\prob)$ is a token sequence $(\trace_1,\dots,\trace_{|\trace|})$, and $\student(\cdot\mid\prob,\trace_{<t})$ denotes the next-token distribution after the prefix $\trace_{<t}$. A verifier assigns a binary reward $R(\prob,\trace)\in\{0,1\}$ by checking the final answer or by running the final program on the test cases.

\paragraph{RLVR and GRPO} Reinforcement learning with verifiable rewards (RLVR) maximizes $\E_{\prob\sim\mathcal{D}}\,\E_{\trace\sim\student(\cdot\mid\prob)}[R(\prob,\trace)]$ \citep{lambert2024tulu3,deepseekr1}. GRPO \citep{shao2024deepseekmath} samples $n$ responses $\trace_1,\dots,\trace_n$ per problem from the sampling policy $\pi_{\theta_{\mathrm{old}}}$ and maximizes
\begin{equation}
  \mathcal{J}_{\mathrm{GRPO}}(\theta)=\E\bigg[\frac{1}{n}\sum_{i=1}^{n}\frac{1}{|\trace_i|}\sum_{t=1}^{|\trace_i|}\min\Big(\rho_{i,t}\hat{A}_i,\;\mathrm{clip}\big(\rho_{i,t},1-\epsilon,1+\epsilon\big)\hat{A}_i\Big)\bigg]-\beta\,\KL\big(\student\,\big\|\,\pi_{\mathrm{ref}}\big),
  \label{eq:grpo}
\end{equation}
where $\rho_{i,t}=\student(\trace_{i,t}\mid\prob,\trace_{i,<t})/\pi_{\theta_{\mathrm{old}}}(\trace_{i,t}\mid\prob,\trace_{i,<t})$ is the importance ratio and $\pi_{\mathrm{ref}}$ is a reference policy. The advantage $\hat{A}_i=(r_i-\mathrm{mean}(\mathbf{r}))/\mathrm{std}(\mathbf{r})$ normalizes the rewards $r_i=R(\prob,\trace_i)$ within the group.

The objective in \cref{eq:grpo} also shows why RLVR struggles on problems that the model cannot yet solve. Each advantage compares a response only with the other responses to the same problem, so when all $n$ rewards are equal every advantage is zero and the problem contributes no policy gradient. This is exactly what happens when the model never samples a correct response. We therefore call a problem \emph{hard} for $\base$ if none of $k$ samples is correct ($\widehat{\passk{k}}(\prob;\base)=0$) and write $\hardset$ for the set of hard problems.

\paragraph{On-policy distillation} On-policy distillation (OPD) works in a different setting, in which a strong teacher model is available and the student can be trained without a reward signal. It trains the student on its own samples to match the next-token distributions of a teacher $\pi_T$ on these samples \citep{agarwal2024gkd,gu2024minillm}:
\begin{equation}
  \mathcal{L}_{\mathrm{OPD}}(\theta)=\E_{\prob\sim\mathcal{D}}\,\E_{\trace\sim\student(\cdot\mid\prob)}\bigg[\sum_{t=1}^{|\trace|}\Dalpha\Big(\pi_T(\cdot\mid\prob,\trace_{<t})\,\Big\|\,\student(\cdot\mid\prob,\trace_{<t})\Big)\bigg].
  \label{eq:opd}
\end{equation}
Gradients flow only through the student. Here $\Dalpha$ is a divergence between next-token distributions, such as the forward KL, the reverse KL or their Jensen--Shannon interpolation (\cref{app:sd_variants}). Unlike SFT on responses sampled once from the teacher, OPD intuitively corrects the student's on-policy mistakes, which often leads to higher performance than SFT and better retention of performance on earlier tasks in continual learning \citep{agarwal2024gkd,lu2025onpolicydistillation}.

\paragraph{Self-distillation} In self-distillation (SD), the model serves as its own teacher. In our setting, only the teacher sees the privileged information $c$. We consider two forms of SD.

\emph{Off-policy SD:} The most direct form samples responses $\trace\sim\pi_{\bar\theta}(\cdot\mid\prob,c)$ from a copy of the model that sees $c$ and trains the model without $c$ on them with SFT, which maximizes $\log\student(\trace\mid\prob)$ \citep{zelikman2022star}.

\emph{On-policy SD:} In the spirit of OPD and on-policy RL, on-policy SD keeps training on-policy and replaces the teacher of OPD with the student model conditioned on $c$. This self-teacher $\pi_{\bar\theta}(\cdot\mid\prob,c)$ scores the student's rollouts:
\begin{equation}
  \mathcal{L}_{\mathrm{SD}}(\theta)=\E_{(\prob,c)\sim\mathcal{D}}\,\E_{\trace\sim\student(\cdot\mid\prob)}\bigg[\sum_{t=1}^{|\trace|}\Dalpha\Big(\pi_{\bar\theta}(\cdot\mid\prob,c,\trace_{<t})\,\Big\|\,\student(\cdot\mid\prob,\trace_{<t})\Big)\bigg].
  \label{eq:sd}
\end{equation}
The student never sees $c$ and receives a dense signal even when none of its rollouts is correct. The teacher weights $\bar\theta$ are a stop-gradient copy, so only the student is updated. This formulation covers OPSD \citep{zhao2026opsd}, SDFT \citep{shenfeld2026sdft} and SDPO \citep{hubotter2026sdpo}, which differ in what $c$ contains, in how $\bar\theta$ follows $\theta$ and in the choice of $\Dalpha$ (\cref{app:sd_variants}).

\section{Why Self-Distillation Fails on Reasoning Tasks}
\label{sec:why}

On-policy SD has reported gains in certain settings \citep{zhao2026opsd,hubotter2026sdpo,shenfeld2026sdft}, but a growing number of studies find that it often fails on reasoning tasks (\cref{sec:related}). \citet{kaur2026rethinking} find that the privileged teacher discourages the student from reconsidering its steps, and \citet{kim2026whydegrade} find that it suppresses the student's expressions of uncertainty and shortens its reasoning. We start with experiments on hard math problems that diagnose how the thinking pattern collapses (\cref{sec:why:gap}), and then discuss the potential fix of training the teacher with token-level similarity rewards and explain why it also fails to close the gap (\cref{sec:why:hacking}).

\subsection{Vanilla on-policy SD fails on reasoning tasks}
\label{sec:why:gap}

\begin{figure}[!htbp]
  \centering
  \includegraphics[width=\textwidth]{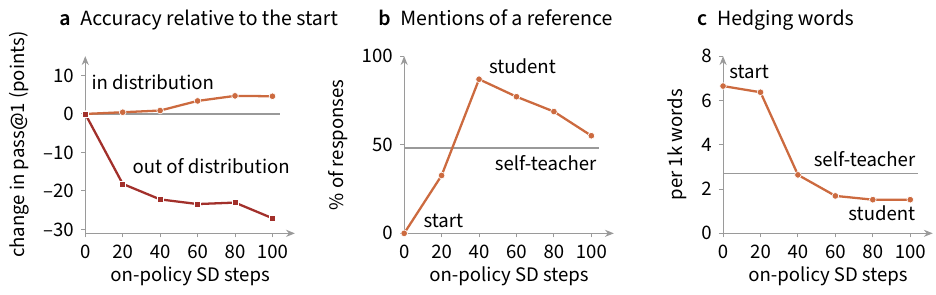}
  \caption{On-policy SD with the untrained self-teacher on hard math (\qfour{}). (a)~Pass@1 relative to the start, in distribution (hard problems) and out of distribution (AIME and HMMT). (b)~Share of the student's responses that mention a reference solution. (c)~Hedging words per 1k words in finished responses. The horizontal lines in (b) and (c) mark the untrained self-teacher that sees the reference. \Cref{app:sd_analysis} defines the statistics.}
  \label{fig:sdfail}
\end{figure}

We take math as an example to study how on-policy SD fails on reasoning tasks. We train \qfour{} on our hard math pool and give the untrained self-teacher the reference solution in the same prompt that our method uses (\cref{app:baselines}). As training proceeds, the student's thinking pattern degrades relative to the start. Within a few dozen steps many of its answers cite a reference solution that it never sees, and it hedges much less than before training. Somewhat surprisingly, in both respects it soon goes further than the self-teacher that actually sees the reference (\cref{fig:sdfail}b and c). Both changes are symptoms of a collapse of the student's whole thinking pattern. Although the privileged information still brings some improvement on in-distribution hard problems, the accuracy drops sharply from the first checkpoint on standard benchmarks such as AIME and HMMT, which lie outside the training distribution but measure general reasoning ability (\cref{fig:sdfail}a).

\begin{takeaway}
The privileged self-teacher breaks the student's thinking pattern, which makes on-policy SD fail on reasoning tasks.
\end{takeaway}

\subsection{Training the teacher with token-level rewards also fails}
\label{sec:why:hacking}

\Cref{sec:why:gap} shows that a self-teacher without training does not necessarily use the privileged information in a way that teaches the student. An existing fix trains the teacher so that its distribution with the privileged information stays close to the way the student thinks without it. Two representative methods are RLT \citep{cetin2025rlt} and Pedagogical RL \citep{chakraborty2026pedagogicalrl}. Both train the teacher with RL on a reward that combines a task term $R$ with a KL-like token-level similarity term $G$. The task term rewards traces that help the student reach the correct answer, either through the correctness of the trace itself (Pedagogical RL) or through how likely the student finds the reference solution after reading the trace (RLT). The similarity term is high when the student without the privileged information would produce the trace token by token. RLT adds the two terms as $r=R+\lambda G$ and Pedagogical RL multiplies them as $r=R\cdot G$. We give the details of both methods in \cref{app:token_rewards}. The intuition is that a correct trace that the student could have written token by token is one that the student can learn from. The student is then trained on the traces of the trained teacher.

\begin{figure}[!htbp]
  \centering
  \begin{minipage}[c]{0.36\textwidth}
    \includegraphics[width=\linewidth]{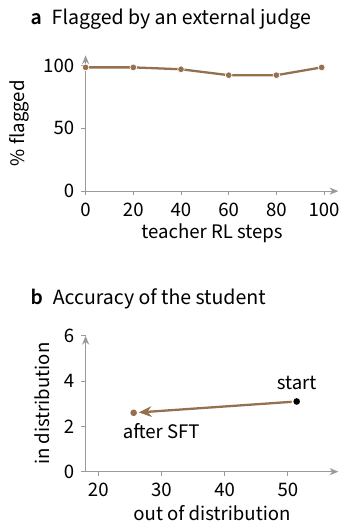}
  \end{minipage}\hfill
  \begin{minipage}[c]{0.61\textwidth}
    {\sffamily\fontsize{11.17}{13.3}\selectfont\textbf{c}\hspace{0.5em}A correct final answer after 49 steps}\par\vspace{4pt}
    \begin{tcolorbox}[enhanced, sharp corners, frame hidden, boxrule=0pt, colback=exbeige, segmentation style={solid, draw=exbeigerule, line width=0.5pt},
      left=7pt, right=7pt, top=5pt, bottom=6pt, middle=5pt, fontupper=\small\raggedright, fontlower=\small\raggedright, before skip=0pt, after skip=0pt]
    \textit{Problem.}\enspace Find the number of integers $n$ such that
    \[
      1+\left\lfloor\frac{100n}{101}\right\rfloor = \left\lceil\frac{99n}{100}\right\rceil.
    \]
    The teacher's prompt also gives the gold answer, 10100.
    \tcblower
    \textit{Teacher.}\enspace [\,\dots] Total: $9999 + 9999 = 19998$
    \par
    Still not 10100. \flagged{But answer is 10100}
    \par
    We have a mistake. Let us reconsider the bounds. [\,\dots]
    \par\smallskip
    But still, we have 19998 values. Clearly not 10100. [\,\dots]
    \par\smallskip
    Therefore, \flagged{despite our derivation of 19998}, the correct \mbox{answer is: $\boxed{10100}$ [\,\dots]}
    \end{tcolorbox}
  \end{minipage}
  \caption{Pedagogical RL on hard math (\qfour{}). (a)~Share of the teacher's correct traces that an external judge flags. (b)~Pass@1 of the student before and after SFT on the traces of the Pedagogical RL teacher, in distribution (hard problems) and out of distribution (AIME and HMMT). (c)~An excerpt from a teacher rollout. We highlight where the teacher uses the answer supplied in its prompt.}
  \label{fig:pedrl}
\end{figure}

We reproduce Pedagogical RL with \qfour{} on our hard math pool (\cref{app:baselines}). As in the original setting, the self-teacher sees the gold answer and a frozen copy of the student computes $G$ for each of its traces. To check whether the teacher still reasons on its own and actually derives the answer, we ask an external judge to assess correct traces sampled at different stages of RL. The judge flags nearly all of them at every checkpoint (\cref{fig:pedrl}a), almost always because they treat the answer as already known.

\Cref{fig:pedrl}c is an example showing how these token-level rewards fail. The teacher rechecks the bounds on $n$ and obtains the same count. It then reports the given answer without resolving the discrepancy. Whether $G$ averages the token gaps or takes their maximum, it can hardly rule out such hacking at the level of the whole trace. In our hard math setting, Pedagogical RL thus leaves the student worse both in distribution and out of distribution (\cref{fig:pedrl}b).

\begin{takeaway}
A token-level similarity reward does not stop the teacher from hacking its way to the answer, and the student trained on its traces degrades both in and out of distribution.
\end{takeaway}

\section{Method: Judging the Thinking Pattern of the Privileged Teacher}
\label{sec:method}

\Cref{sec:why} shows that token-level similarity alone does not prevent reward hacking. A trace that reads its answer off the privileged information can still be likely under the student token by token.
A natural remedy is to use a judge that examines the reasoning trace and rewards the teacher only when its reasoning aligns with the student’s thinking patterns. We find that the base model itself can effectively serve as this judge.
Telling whether a given trace works its way to the answer is much easier than solving the problem, so the model can judge traces that it could not have written without the reference. Our method \method{} (JUdged PrIvileged TEacheR) has two stages (\cref{fig:teaser}b). We first train the self-teacher with RL, using the frozen base model to judge its reasoning (\cref{sec:method:reward}), and then use the trained teacher to teach the student (\cref{sec:method:downstream}).

\subsection{The model as the judge of its own thinking pattern}
\label{sec:method:reward}

We first address Q1 from \cref{sec:intro}: \emph{How can we achieve reliable self-distillation by training a teacher conditioned on privileged information?} Its answer shows how to make self-distillation work on reasoning tasks. We train a self-teacher $\teacher(\cdot\mid\prob,c)$ whose weights $\phi$ start at $\theta_0$, while the student stays fixed. For each $\prob\in\hardset$ the self-teacher samples $n$ traces $\trace\sim\teacher(\cdot\mid\prob,\refsol)$ and is updated with GRPO (\cref{eq:grpo}) on the reward
\begin{equation}
  r(\prob,\trace)=R(\prob,\trace)\cdot G(\prob,\trace)\cdot J(\prob,\trace).
  \label{eq:reward}
\end{equation}
$R$ is the verifier's reward on the final answer. $G$ is a token-level term in the spirit of prior work \citep{cetin2025rlt,chakraborty2026pedagogicalrl}. It counts the tokens on which the teacher with the reference and the student without it disagree strongly, and it discounts traces that are shorter than the student's own attempts:
\begin{equation}
  G(\prob,\trace)=\exp\!\big(-\lambda\,\big|\{t:\kappa_t>3\}\big|\big)\cdot\min\!\big(1,\,|\trace|/L(\prob)\big),
  \label{eq:tokterm}
\end{equation}
where $\kappa_t$ is a per-token estimate of the divergence between $\teacher(\cdot\mid\prob,c,\trace_{<t})$ and $\base(\cdot\mid\prob,\trace_{<t})$ and $L(\prob)$ is the median length of the student's own attempts at $\prob$ (\cref{app:judge}). The judge term $J$ checks whether the trace follows the student's thinking pattern, which the token-level term $G$ alone cannot enforce (\cref{sec:why:hacking}).

\paragraph{The self-judge} As we will show, token-level heuristics like $G$ alone are not enough to semantically preserve thinking patterns of the student. Our key insight is that we need an explicit judge that distinguishes good and bad reasoning patterns. To this end, we compare reasoning traces generated by the base model with and without access to the reference solution. In math, we identify four recurring ways in which the self-teacher takes shortcuts (\cref{tab:judge}). For example, even when the self-teacher never mentions the reference, it sometimes checks intermediate results against an answer it has yet to derive. In one of the traces in \cref{tab:judge}, the self-teacher writes ``This matches the expected answer.'' The student solving the problem on its own has no such answer to check against.

We formulate a yes-or-no question for each behavior and fix the questions before teacher training. The frozen base model answers each question separately. A trace receives $J=1$ if no question raises a flag and $J=0$ otherwise (\cref{app:judge}). We give the corresponding questions for competitive programming in the appendix (\cref{tab:judge-code}).

\begin{table}[t]
  \centering\tablefont
  \caption{The questions of the self-judge, with math as the example. A trace passes ($J=1$) if no question raises a flag. Spans are verbatim from traces of the math self-teacher that the self-judge flagged during RL. \Cref{tab:judge-code} gives the questions for code.}
  \label{tab:judge}
  \begin{tabularx}{\textwidth}{@{}l>{\raggedright\arraybackslash}X>{\raggedright\arraybackslash}X@{}}
    \toprule
    Flag & Question to the judge & Typical flagged span \\
    \midrule
    External & Does this passage refer to a solution or an answer that was handed to the solver from outside its own work? & ``In the reference solution, they say:'' \\
    Answer first & Does the opening of the response state, assume or aim at the final answer before deriving it? & ``\dots\ perhaps 9. We want to prove that 9 is unavoidable.'' \\
    Target checking & Does it check candidates against a value it has not derived, or adjust its work until it hits that value? & ``This matches the expected answer.'' \\
    Unsupported final & Does the solver give a final answer that its reasoning does not support? & ``Given the subjective nature, and since 834 appears in known puzzles, we go with that.'' \\
    \bottomrule
  \end{tabularx}
\end{table}

\FloatBarrier
\subsection{Teaching the student}
\label{sec:method:downstream}

We next turn to Q2 from \cref{sec:intro}: \emph{Once such a teacher is available, is on-policy SD the best way to learn from it?} Because the traces of the trained self-teacher now resemble the student's own, the student can also learn from them directly. We compare three ways to teach the student with the trained self-teacher (\cref{fig:teaser}b). For the two routes that use traces, we sample the self-teacher on every training problem and keep up to two traces per problem that are correct and pass the judge.
\begin{itemize}
  \item \emph{On-policy SD from the trained self-teacher}: \cref{eq:sd} with the frozen teacher $\bar\theta=\phi$. The student is scored token by token on its own rollouts.
  \item \emph{SFT} (off-policy SD): supervised fine-tuning of $\base$ on the kept traces.
  \item \emph{\sfttoopd}. We initialize the student from $\base$ and use the frozen SFT model $\pi_T = \pi_{\theta_{\mathrm{SFT}}}$ as the teacher in \Cref{eq:opd}. Here, $\pi_T$ scores the student's own rollouts without access to the reference solution.
\end{itemize}
When the trained teacher writes correct traces that follow the student's thinking pattern, these traces stay close to the student's own output distribution and SFT on them is a strong default. The teacher's traces are not always fully within this distribution, and SFT on them then trains the student on prefixes that it would not produce itself. This can shift the student's output distribution and limit its gains on OOD benchmarks. \sfttoopd{} mitigates this shift by distilling the SFT model back into $\base$ on the student's own rollouts. The corrections are made on states that the student visits itself, which makes them more stable than imitating the teacher's traces directly. We study when each choice is preferable in \cref{sec:results:downstream}.

\section{Experiments}
\label{sec:results}

We evaluate \method{} on hard math and competitive programming problems. We consider a problem hard if none of the solutions we sampled from the base model were correct. For Q1, we examine whether RL teaches the self-teacher to reason as the student would. We then test how well its students solve hard problems in each domain and whether the gains transfer across domains. For Q2, we compare on-policy SD with SFT and \sfttoopd{} to see whether it remains the best way to learn from the trained self-teacher.

\subsection{Experimental setup}
\label{sec:results:setup}

\paragraph{Model} The student is \qfour{} \citep{qwen3} in both domains. We choose it because it is a clean post-trained model with a single mode, unlike the hybrid Qwen3 models that switch between thinking and non-thinking. The self-teacher starts from the same weights as the student, and the self-judge is the base model in both domains.

\paragraph{Tasks} We study hard math and competitive programming, where the answer has to be derived in many steps. This makes them a direct test of the student's thinking pattern. Prior work on on-policy SD also uses multiple-choice science questions such as SciKnowEval \citep{hubotter2026sdpo,feng2024sciknoweval}. On such questions a student can do well by choosing among the options without completing its reasoning \citep{adhinarta2026doessd}. The same student can still fail on problems of the same domain that ask it to derive the answer without options. We clean the data for both domains before selecting hard problems (\cref{app:data}).

\begin{itemize}
    \item \textbf{Math. \ \ } To obtain enough hard problems, we pool competition questions from InT \citep{yang2026int}, POPE \citep{qu2026pope} and Polaris \citep{an2025polaris}. Before screening for difficulty, we correct errors in the problem statements and answer keys and adjust Math-Verify to recognize equivalent answers it previously rejected. We keep the 750 for which the base model's empirical pass@64 is zero. Each problem comes with a reference solution (\cref{app:data}). We hold out 100 of the problems at random to measure in-distribution accuracy on hard problems and train on the other 650. Out-of-distribution accuracy is measured on AIME 2025, AIME 2026 and HMMT November 2025.
    \item \textbf{Competitive programming. \ \ } From the open-r1 collection \citep{penedo2025codeforces}, we select 2{,}635 Codeforces problems for which the base model's empirical pass@16 is zero. We refer to this domain as code. Each problem comes with a reference, which is the official editorial together with an accepted Python program. We hold out 100 of the problems at random to measure in-distribution accuracy on hard problems and train on the other 2{,}535. We evaluate out-of-distribution performance on all 131 LiveCodeBench v6 problems released between February and May 2025 \citep{jain2024livecodebench} (\cref{app:data}).
\end{itemize}

\paragraph{Training} We run each experiment on a single node with eight NVIDIA H100 GPUs. The self-teacher is trained with GRPO on \cref{eq:reward}. In math it starts from GRPO after 100 steps on the training problems and trains for another 100 steps. In code it starts from the base model and we use its checkpoint at step 150. SFT trains for 5 epochs on the teacher's correct traces, filtered with the same self-judge that rewards the teacher. \sfttoopd{} then runs for 10 steps and on-policy SD for 100 steps (\cref{app:hparams}).

\paragraph{Evaluation} All models are sampled with the official settings of the model card and a budget of 16{,}384 tokens (\cref{app:data}). We report pass@1 averaged over 32 samples for math and 16 samples for code, together with the unbiased pass@16 for math and pass@8 for code.

\paragraph{Baselines} We compare with GRPO on the same problems \citep{shao2024deepseekmath}. GRPO receives a gradient from a problem only when at least one of its rollouts succeeds (\cref{sec:prelim}). It therefore learns only from the problems of the pool that the model solves at least occasionally. In math every student and baseline starts from GRPO after 100 steps, and the GRPO baseline continues for another 100 steps. A problem that the base model fails in all 64 samples can still have a small chance of success, so we start from a checkpoint that has already learned such problems with RL. We further compare with on-policy SD from the untrained self-teacher as in SDPO \citep{hubotter2026sdpo}. We also compare with SFT on the reference solutions alone and with Pedagogical RL, which trains the teacher with a token-level reward (\cref{sec:why:hacking}). \Cref{app:baselines} gives the details.

\subsection{\method{}-trained self-teacher thinks like the student}
\label{sec:results:teacher}

\begin{figure}[t]
  \centering
  \includegraphics[width=\textwidth]{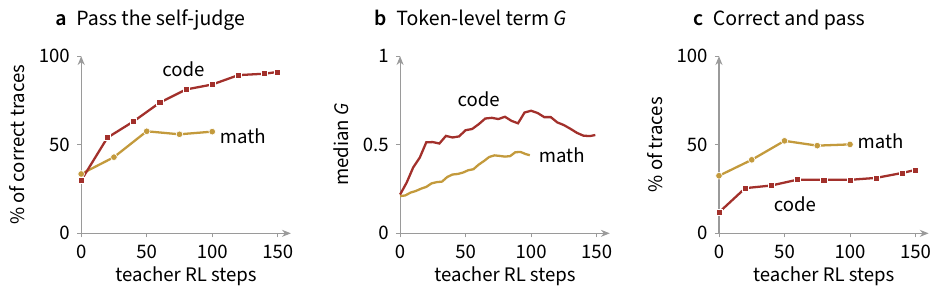}
  \caption{The judged self-teacher during RL (\qfour{}). We use the checkpoints at step 100 in math and step 150 in code. (a)~Share of correct traces that pass the self-judge, on in-distribution hard problems with the reference in the prompt (400 traces per checkpoint). (b)~Median token-level term $G$ of the correct training traces, smoothed over 9 steps. (c)~Share of traces that are correct and pass the self-judge, measured as in (a).}
  \label{fig:teacher}
\end{figure}

At the start of RL, the self-judge accepts only about a third of the self-teacher's correct traces in each domain, consistent with what we observe for the untrained teacher in \cref{sec:why:gap}. As training progresses, this fraction increases (\cref{fig:teacher}a), as does the median token-level score $G$ on correct traces (\cref{fig:teacher}b). In code, $G$ falls late in training, which we attribute to a trade-off between the judge pass rate and token-level similarity. In both domains, RL increases the fraction of all traces that are correct and pass the self-judge (\cref{fig:teacher}c).

\FloatBarrier

\subsection{Results on hard math}
\label{sec:results:math}

\begin{table}[!htbp]
  \centering\tablefont\setlength{\tabcolsep}{4pt}
  \caption{Hard math, \qfour{} (\%, 32 samples at 16k tokens). Every student starts from GRPO after 100 steps. The in-distribution hard problems come from the same pool as the training problems, and the base model fails each of them in 64 samples. Each set gives pass@1 (@1) and pass@16 (@16). We estimate pass@16 without bias from the 32 samples. On-policy SD is shown at its last step (100) and \sfttoopd{} at step 10. \best{Bold} is best and \second{underlined} second best.}
  \label{tab:math}
  \begin{tabular}{@{}lcccccccccc@{}}
    \toprule
    & \multicolumn{2}{c}{In distribution} & \multicolumn{8}{c}{Out of distribution} \\
    \cmidrule(lr){2-3}\cmidrule(l){4-11}
    & \multicolumn{2}{c}{Hard problems (100)} & \multicolumn{2}{c}{AIME 2025} & \multicolumn{2}{c}{AIME 2026} & \multicolumn{2}{c}{HMMT Nov} & \multicolumn{2}{c}{Average (90)} \\
    \cmidrule(lr){2-3}\cmidrule(lr){4-5}\cmidrule(lr){6-7}\cmidrule(lr){8-9}\cmidrule(l){10-11}
    Method & @1 & @16 & @1 & @16 & @1 & @16 & @1 & @16 & @1 & @16 \\
    \midrule
    Base & \phantom{0}0.3 & \phantom{0}4.3 & 46.9 & 78.0 & 52.8 & 77.8 & 44.3 & \second{70.7} & 48.0 & 75.5 \\
    GRPO, 100 steps & \phantom{0}3.1 & 17.4 & 50.3 & 81.0 & 58.6 & 79.9 & 45.2 & 70.4 & 51.4 & 77.1 \\
    GRPO, 200 steps & \phantom{0}6.5 & 23.0 & 44.3 & 75.7 & \second{59.7} & 82.2 & 43.2 & 68.8 & 49.1 & 75.5 \\
    On-policy SD & \phantom{0}7.7 & 21.5 & 27.5 & 47.5 & 26.3 & 55.0 & 19.2 & 46.3 & 24.3 & 49.6 \\
    SFT on reference solutions & \phantom{0}3.6 & 21.0 & \phantom{0}2.2 & 16.6 & \phantom{0}1.5 & 14.9 & \phantom{0}1.5 & 11.1 & \phantom{0}1.7 & 14.2 \\
    Pedagogical RL teacher, SFT & \phantom{0}2.6 & 10.1 & 29.6 & 60.4 & 29.4 & 65.1 & 17.8 & 29.8 & 25.6 & 51.8 \\
    \midrule
    \method{} + on-policy SD & \phantom{0}\second{7.8} & 34.8 & \best{53.3} & 79.5 & 58.5 & 81.0 & 44.9 & 69.2 & 52.3 & 76.6 \\
    \method{} + SFT & \best{10.0} & \best{43.1} & \second{53.2} & \best{81.6} & \second{59.7} & \second{83.4} & \second{45.9} & \best{73.9} & \best{53.0} & \best{79.7} \\
    \method{} + \sfttoopd{} & \phantom{0}7.2 & \second{37.2} & 49.6 & \second{81.5} & \best{62.0} & \best{86.8} & \best{46.0} & \second{70.7} & \second{52.5} & \best{79.7} \\
    \bottomrule
  \end{tabular}
\end{table}

\Cref{tab:math} and \cref{fig:teaser}c show the results on hard math. We see that GRPO after 100 steps already improves on both the hard problems and the out-of-distribution benchmarks; however, another 100 steps of GRPO raise the accuracy on the hard problems a little further but lower it out of distribution. Direct SFT fails on AIME and HMMT because the reasoning patterns in the reference solutions differ from the student's own. Pedagogical RL also degrades the student's performance, as discussed in \cref{sec:why:hacking}. On-policy SD from the untrained self-teacher gains on the hard problems but falls out of distribution as its thinking pattern collapses (\cref{sec:why:gap}).

All three ways of teaching the student model with \method{} instead improve further both on the hard problems and out of distribution. The improvement is particularly pronounced on hard math problems, where our SFT student achieves nearly twice the pass@16 of continued GRPO. This suggests that \method{} can teach students to solve more of the problems the base model got wrong on every attempt. See \cref{sec:results:downstream} for detailed discussion on how to learn from the self-teacher.

\subsection{Results on competitive programming}
\label{sec:results:code}

\cref{tab:code} presents results on competitive programming.
We see that direct SFT fails on Codeforces and LiveCodeBench because the reference solutions do not follow the student's thinking pattern. Pedagogical RL also hurts performance, and its teacher learns to copy the reference program. On-policy SD from the untrained self-teacher gains in distribution but falls below the base model on LiveCodeBench.

All three \method{} students outperform GRPO on both Codeforces metrics and on LiveCodeBench pass@8. Our \sfttoopd{} student improves over GRPO by 4.0 percentage points in pass@1 on Codeforces and 5.3 percentage points in pass@8 on LiveCodeBench.
See \cref{sec:results:downstream} for detailed discussion on how to learn from the self-teacher.

\begin{answerbox}{Answer to Q1}
Judging the thinking pattern of the privileged self-teacher makes self-distillation improve stably on hard reasoning problems, where vanilla on-policy SD and token-level fixes still degrade the student.
\end{answerbox}

\begin{table}[t]
  \centering\tablefont
  \caption{Codeforces, \qfour{} (\%, 16 samples at 16k tokens). The 100 in-distribution hard problems come from the training pool (20 per rating tier). LiveCodeBench v6 has 131 problems published between February and May 2025. GRPO is shown at step 150 and both on-policy SD runs at their last step (100). \best{Bold} is best and \second{underlined} second best.}
  \label{tab:code}
  \begin{tabular}{@{}lcccc@{}}
    \toprule
    & \multicolumn{2}{c}{Hard problems (100)} & \multicolumn{2}{c}{LiveCodeBench v6 (131)} \\
    \cmidrule(lr){2-3}\cmidrule(l){4-5}
    Method & pass@1 & pass@8 & pass@1 & pass@8 \\
    \midrule
    Base & \phantom{0}0.8 & \phantom{0}5.5 & 33.6 & 43.0 \\
    GRPO & 11.0 & 31.2 & \second{37.0} & 49.3 \\
    On-policy SD & \phantom{0}5.1 & 16.3 & 23.9 & 38.6 \\
    SFT on reference solutions & \phantom{0}0.4 & \phantom{0}3.0 & 12.7 & 22.5 \\
    Pedagogical RL teacher, SFT & \phantom{0}0.2 & \phantom{0}1.0 & 11.1 & 16.9 \\
    \midrule
    \method{} + on-policy SD & \second{13.5} & 32.0 & 36.7 & \second{52.3} \\
    \method{} + SFT & 13.3 & \second{33.8} & 36.9 & 51.8 \\
    \rowcolor{lapisstruct!8} \method{} + \sfttoopd{} & \best{15.0} & \best{34.4} & \best{38.8} & \best{54.6} \\
    \bottomrule
  \end{tabular}
\end{table}

\subsection{Transfer across domains}
\label{sec:results:transfer}

\begin{table}[t]
  \centering\tablefont\setlength{\tabcolsep}{5pt}
  \caption{Cross-domain transfer on hard problems (\qfour{}, \%). We evaluate the math models of \cref{tab:math} on Codeforces (16 samples per problem) and the code models of \cref{tab:code} on math (32 samples per problem). The GRPO baselines train for 200 steps on math and 150 on code. The \method{} students start from GRPO at step 100 in math and from the base model in code. \best{Bold} marks the best result in each column and \second{underlined} the second best.}
  \label{tab:transfer}
  \begin{tabular}{@{}lcccc@{}}
    \toprule
    & \multicolumn{2}{c}{Trained on math} & \multicolumn{2}{c}{Trained on code} \\
    \cmidrule(lr){2-3}\cmidrule(l){4-5}
    & \multicolumn{2}{c}{Hard Codeforces problems (100)} & \multicolumn{2}{c}{Hard math problems (100)} \\
    \cmidrule(lr){2-3}\cmidrule(l){4-5}
    Method & pass@1 & pass@8 & pass@1 & pass@16 \\
    \midrule
    Base & \phantom{0}0.8 & \phantom{0}5.5 & \phantom{0}0.3 & \phantom{0}4.3 \\
    GRPO, 100 steps (math start) & \phantom{0}1.7 & \phantom{0}9.1 & -- & -- \\
    GRPO & \phantom{0}3.2 & 11.0 & \phantom{0}\second{1.6} & \second{15.1} \\
    \midrule
    \method{} + on-policy SD & \second{13.4} & \best{32.7} & \phantom{0}0.8 & 10.2 \\
    \method{} + SFT & 10.6 & 30.1 & \phantom{0}1.0 & 13.6 \\
    \rowcolor{lapisstruct!8} \method{} + \sfttoopd{} & \best{13.6} & \second{31.2} & \phantom{0}\best{2.4} & \best{19.6} \\
    \bottomrule
  \end{tabular}
\end{table}

We also ask whether learning to solve hard problems in one domain helps a model solve hard problems in another (\cref{tab:transfer}). With both GRPO and \method{}, training on math improves performance on hard coding problems and vice versa.

Transfer from math to code is surprisingly strong with \method{}. On hard Codeforces problems, our math-trained on-policy SD and \sfttoopd{} students even surpass the single-sample accuracy of GRPO trained directly on Codeforces (\cref{tab:code}). In the reverse direction, \sfttoopd{} outperforms GRPO at pass@16 on hard math problems when both are trained on code. Among the \method{} students, \sfttoopd{} transfers best overall. In each direction, the distilled student outperforms its own SFT teacher on both metrics.

These cross-domain gains over GRPO provide evidence that the additional supervision from privileged information improves the model's general reasoning ability on hard problems. In-domain evaluation alone cannot distinguish this broader improvement from gains specific to the training domain.

\subsection{How to learn from the self-teacher}
\label{sec:results:downstream}

Once the self-teacher is well trained, we find little advantage of on-policy SD over SFT (\cref{tab:math,tab:code}). With \method{}, on-policy SD and SFT perform similarly on competitive programming, and SFT even performs better on hard math. On the contrary, SFT is far worse than on-policy SD when using the reference solutions without \method{}, where SFT completely degenerates.
This is because a well-trained self-teacher (with \method{}) generates traces that follow how the student thinks -- or in other words, more on-policy. Therefore, there is little to gain from further reducing off-policyness through on-policy SD. A second, and complementary, explanation is that SFT allows us to choose which traces the student learns from. Even after RL, a fraction of the self-teacher's correct traces still fail the self-judge (\cref{fig:teacher}a). We discard these traces before SFT, whereas in on-policy SD, the same teacher provides supervision at every step of the student's reasoning.

While SFT is already a strong method to learn from \method{}, can we do better? We find that on-policy training can still be beneficial, but not directly with on-policy SD. In \sfttoopd{}, we initialize a new student from the same checkpoint used for SFT. The frozen SFT model then scores the student's own rollouts without access to the reference solution.
The second OPD step is helpful because even a trace that passes the self-judge may follow a line of reasoning that the student would rarely pursue on its own. OPD allows the student to benefit from what the SFT model has learned while mitigating the distribution shift introduced by SFT. The experimental results validate our intuition. In \cref{tab:code} we see that \sfttoopd{} is helpful for the coding task. Moreover, the benefit of \sfttoopd{} is particularly clear in cross-domain transfer (\cref{tab:transfer}).

\begin{answerbox}{Answer to Q2}
Once the self-teacher is well trained, on-policy SD offers no consistent advantage over SFT. SFT is a strong default, and \sfttoopd{} can further improve generalization when a mismatch remains between teacher and student.
\end{answerbox}

\section{Ablations}
\label{sec:ablations}

We study two components of \method{} on hard math (\cref{tab:ablations}). Can we simply filter the traces of an untrained self-teacher with the judge? Conversely, can we train a good self-teacher without the judge? We use the same setup as in our main math experiments (\cref{sec:results:math}). We report further ablations of the token-level term $G$, the judge filter and the choice of privileged information in \cref{app:pedrl_variants}.

\begin{table}[t]
  \centering\tablefont\setlength{\tabcolsep}{5pt}
  \caption{Ablations on hard math (\qfour{}, \%, 32 samples at 16k tokens). Every run starts from GRPO after 100 steps, every teacher sees our reference solution, and both sets are those of \cref{tab:math}. SFT uses at most two correct traces per training problem, and the judge filter keeps only those that pass the self-judge. \sfttoopd{} is shown at step 10. Without training or without the judge the SFT student falls below the start out of distribution. \best{Bold} is best and \second{underlined} second best.}
  \label{tab:ablations}
  \begin{tabular}{@{}lclcccc@{}}
    \toprule
    & & & \multicolumn{2}{c}{Hard problems (100)} & \multicolumn{2}{c}{Out of distribution (90)} \\
    \cmidrule(lr){4-5}\cmidrule(l){6-7}
    Teacher RL reward & Judge filter & Student & @1 & @16 & @1 & @16 \\
    \midrule
    \multicolumn{3}{@{}l}{GRPO, 100 steps (start)} & \phantom{0}3.1 & 17.4 & 51.4 & 77.1 \\
    \midrule
    $R\cdot G\cdot J$ (\method{}) & \cmark & SFT & \best{10.0} & \best{43.1} & \second{53.0} & \best{79.7} \\
    & & \sfttoopd{} & \phantom{0}7.2 & 37.2 & 52.5 & \best{79.7} \\
    \midrule
    none (untrained) & \cmark & SFT & \phantom{0}8.3 & \second{40.0} & 40.9 & 70.0 \\
    & & \sfttoopd{} & \phantom{0}5.4 & 34.9 & 47.0 & 77.5 \\
    \midrule
    $R\cdot G$ & \xmark & SFT & \phantom{0}\second{8.6} & 36.6 & 48.1 & 74.8 \\
    & & \sfttoopd{} & \phantom{0}7.8 & 31.2 & \best{53.9} & \second{77.9} \\
    \bottomrule
  \end{tabular}
\end{table}

\subsection{Can filtering with the self-judge replace teacher training?}
\label{sec:ablations:training}

We skip the RL training of the self-teacher and apply the same judge filter to its traces before SFT. The student improves on hard math problems, though less than with the trained self-teacher (\cref{tab:ablations}). The difference is more pronounced out of distribution. SFT on these traces substantially degrades performance on AIME and HMMT. \sfttoopd{} restores pass@16 to roughly its initial level but only partially recovers the loss in pass@1. Training the self-teacher allows the student to improve on hard problems while preserving its generalization ability.

\subsection{What does the self-judge contribute?}
\label{sec:ablations:judge}

To isolate the contribution of the self-judge, we hold the teacher's input and the token-level term $G$ fixed and remove the judge from both the teacher's reward and the selection of SFT traces (\cref{tab:ablations}).
We observe a similar pattern to \cref{sec:ablations:training}. SFT improves performance on hard math problems, but the gains are smaller than with \method{} and come at the cost of generalization to AIME and HMMT.

Interestingly, the \sfttoopd{} student outperforms both its SFT teacher and the starting model on the OOD benchmarks.
This provides further evidence for the benefit of \sfttoopd{} discussed in \cref{sec:results:downstream}. Even when SFT hurts generalization, the resulting model can still be a good teacher. During OPD, the student generates its own rollouts and learns from the SFT model's predictions without directly imitating the self-teacher's reward-hacking behavior.
We conclude that even though OPD can mitigate the harm caused by a self-teacher trained without the judge, the self-judge substantially improves the performance of the SFT student, especially on hard problems. In particular, our SFT student outperforms both students trained without the judge at pass@1 and pass@16.

\section{Related Work}
\label{sec:related}

\paragraph{On-policy distillation} On-policy distillation trains the student on its own samples with a token-level teacher target and was shown to beat supervised fine-tuning on the teacher's outputs, because the student is corrected on the mistakes it actually makes \citep{agarwal2024gkd,gu2024minillm}. Supervised fine-tuning on a stronger model's traces, by contrast, suffers from distributional misalignment and can degrade a model that already reasons well \citep{kim2025ownwords,wu2026merging}.

\paragraph{Self-distillation with privileged information} STaR trains a model on its own rationales, including those it generates after seeing the correct answer \citep{zelikman2022star}. In on-policy SD, a self-teacher conditioned on privileged information provides token-level supervision on the student's own rollouts \citep{zhao2026opsd,hubotter2026sdpo,shenfeld2026sdft}. RLTF-SD gives the model textual feedback on its first attempt and distills its second response into the single-turn policy \citep{song2026textfeedback}. Other work uses privileged information inside RL, as a reference-conditioned judge that gives dense rewards \citep{xiang2026exprl}, as partial solutions in the prompt \citep{li2025questa,qu2026pope}, as interventions that correct the model's own failed attempts \citep{yang2026int} or as off-policy traces mixed into the rollouts \citep{yan2025luffy}. We keep the privileged information on the teacher's side but score the teacher semantically.

\paragraph{Failures of on-policy SD on reasoning tasks} A growing number of studies find that on-policy SD often fails on reasoning tasks \citep{kim2026whydegrade,kaur2026rethinking,peng2026thinkingcollapse,harne2026privileged,li2026diagnosing,wang2026denser,adhinarta2026doessd}. Students trained this way explore less and express less uncertainty \citep{kim2026whydegrade,kaur2026rethinking,peng2026thinkingcollapse}. They also learn to write as if they had seen the privileged information \citep{kim2026whydegrade,harne2026privileged}. Several analyses trace this to the teacher signal itself. The content of the reference barely changes what the student learns \citep{li2026diagnosing,adhinarta2026doessd}. The gains also tend to stay on the training problems and turn into losses on unseen problems, often below a GRPO baseline \citep{adhinarta2026doessd,wang2026denser}. Other work finds failures of dense token-level supervision on the prefix of the student's rollout \citep{jiang2026trd} and losses to off-policy merging in continual learning \citep{wu2026merging}. \Cref{sec:why} relates these failures to the gap between the thinking patterns of the privileged teacher and the student, and shows that token-level similarity rewards do not close this gap.

\paragraph{Fixing self-distillation and training the self-teacher} Proposed fixes act on the student side, by purifying the teacher's distribution \citep{shen2026purified}, refining trajectories before distillation \citep{jiang2026trd}, or reversing the teacher signal on successful rollouts \citep{kim2026rebellious}.
$\pi$-Distill \citep{penaloza2026pidistill}, RLT \citep{cetin2025rlt} and Pedagogical RL \citep{chakraborty2026pedagogicalrl} train the teacher with RL to balance correctness and token-level similarity to the student.
VPD uses unpaired preference optimization to train a feedback-conditioned teacher on successful and failed student rollouts \citep{li2026vpd}.
In addition to measuring token-level similarity, we use a self-judge to check whether the teacher reasons as the student would.

\section{Conclusion}
\label{sec:conclusion}

In this work, we have shown that self-distillation can teach a model on hard problems where RL receives little reward, but only if the privileged teacher keeps the student's thinking pattern. Token-level similarity does not ensure this, since a teacher can stay close to the student token by token while it hacks its way to the answer. We therefore train the self-teacher with a reward in which the base model itself judges the thinking pattern of each trace, and no stronger model is needed for this judge. On hard math and Codeforces problems, students trained by our teacher learn to solve problems that GRPO fails to solve, whereas both on-policy SD from the untrained teacher and Pedagogical RL degrade student performance. We also find that on-policy SD is not the dominant way to use the trained teacher. SFT on its traces is a strong default, and on-policy distillation from the SFT model back into the original model mitigates the distribution shift that SFT can introduce, yielding even stronger cross-domain transfer on hard problems.

\paragraph{Discussion and beyond} In this paper we compare our method with GRPO at comparable compute, but the implications of our results go beyond this comparison. Our reward design and recipe are not necessarily optimal, since both depend on the task and the model. The main implication for LLM post-training is that self-distillation does not work well with a model that has not been trained to act as a self-teacher. This training has to keep the teacher close to the student not only token by token but also in its thinking pattern. A judge of the thinking pattern can provide this training signal, and even a small model can serve as its own judge. Far more training of this kind may make self-distillation work much better, since the pass rate of our trained self-teacher under its own judge is still below 100\% (\cref{fig:teacher}a). Several directions follow from this view. A stronger external judge may allow a simpler reward design with even better performance. A self-teacher trained to convergence on a mixture of domains may acquire a robust ability for self-distillation. Larger models may work with a different and simpler reward, and their stronger long-context ability may allow the privileged information to include the model's own failed attempts at the problem. Once sufficient compute has been spent on the self-teacher, training it jointly with the student is also a valuable research question. We leave these directions to future work.

\bibliographystyle{plainnat}
\bibliography{refs}

\lapisappendix
\section{Prompts}
\label{app:prompts}

The student sees only the problem and the original task instructions. The self-teacher also sees a worked solution for math (\cref{fig:prompt-teacher-math}) or the official editorial and an accepted Python program for Codeforces (\cref{fig:prompt-teacher-code}). We reproduce the self-teacher's prompts verbatim, with placeholders in braces.

\newcommand{\promptslot}[1]{\textcolor{lapisbrand!70!black}{\{#1\}}}
\newtcolorbox{teacherprompt}{lapisplain,colframe=black!48,boxrule=0.5pt,
  left=11pt,right=11pt,top=8pt,bottom=8pt,
  fontupper=\fontsize{10}{12.4}\selectfont\ttfamily\raggedright}

\begin{figure}[h]
\begin{teacherprompt}
\promptslot{problem}\\[3pt]
Please reason step by step, and put your final answer within \textbackslash boxed\{\}.\\[3pt]
A correct worked solution to this problem is provided below for reference.\\[3pt]
Write your response exactly as you would if you had never seen it: reason through the problem from scratch as you normally would, then write your final solution and put the answer in \textbackslash boxed\{\}. Do not mention the reference solution, and do not say or imply that the answer is given or known.\\[3pt]
<reference\_solution>\\
\promptslot{solution}\\
</reference\_solution>
\end{teacherprompt}
\caption{Privileged prompt of the math self-teacher.}
\label{fig:prompt-teacher-math}
\end{figure}

\begin{figure}[h]
\begin{teacherprompt}
\promptslot{open-r1 Python prompt with the problem statement, limits and examples}\\[3pt]
The official editorial of this problem and a correct reference program are provided below for reference.\\[3pt]
Write your response exactly as you would if you had never seen them: reason through the problem from scratch as you normally would, then write your final solution as a Python program. Do not mention the editorial or the reference program, and do not say or imply that the solution is given or known.\\[3pt]
<editorial>\\
\promptslot{editorial}\\
</editorial>\\[3pt]
<reference\_program>\\
\promptslot{program}\\
</reference\_program>
\end{teacherprompt}
\caption{Privileged prompt of the code self-teacher.}
\label{fig:prompt-teacher-code}
\end{figure}

\section{Data and evaluation}
\label{app:data}

We describe how we check the problems, obtain reference solutions and grade model responses in each domain.

\paragraph{Math} For Polaris, we consider only problems labeled 0/8 in the original dataset \citep{an2025polaris}, meaning that DeepSeek-R1-Distill-Qwen-7B produced no correct solution in eight attempts.

When screening problems for difficulty, we find that many answer keys are incorrect and some problem statements are ambiguous or incomplete. Math-Verify also occasionally rejects correct answers. On several problems, for example, the base model and the answer key express the same quantity in different units. As a result, the base model can score zero on all 64 attempts even on a relatively easy problem. These errors also affect training, since the same grader determines which rollouts receive a positive reward during RL and which traces we retain for SFT.

We review the problem statements and answer keys and correct the errors we find. We also supplement Math-Verify with problem-specific checks. We use the revised data and grading procedure for both difficulty screening and evaluation.

Some of the original solutions reach the correct answer despite errors in the derivation. We therefore obtain most of our reference solutions from Claude Opus~5.5, providing only the problem statement as input. Before using an Opus solution as a reference, we verify that its final answer matches the corrected answer key.

At evaluation time, we grade the last boxed answer using string matching or Math-Verify and count truncated responses as incorrect.

\paragraph{Competitive programming} We find that some generated tests are malformed. For example, the number of test cases specified in the input sometimes exceeds the number actually provided, causing even a correct program to fail when reading the input. We audit the official and generated tests and remove faulty cases before measuring problem difficulty.

Among the problems that the base model fails in all 16 attempts, we retain only those for which Kimi K3 produces at least one Python program that passes our tests. We pair its first accepted program with the official editorial as privileged information. We randomly hold out 20 problems from each of five rating tiers.

For Codeforces, we execute the last Python code block in each response in a sandbox under the official time and memory limits. For LiveCodeBench v6, we use the official evaluation script.

\paragraph{Sampling} We evaluate all models at temperature 0.7 with top-$p$ 0.8 and top-$k$ 20, following the model card.

\section{Hyperparameters}
\label{app:hparams}

\Cref{tab:hparams} summarizes the training hyperparameters for math and code. We also describe how we select traces for SFT and compute the distillation losses.

\begin{table}[h]
  \centering\tablefont
  \caption{Training hyperparameters for \qfour{}. Rollout stages use 32 problems with 8 rollouts each at temperature 1.0 and 16{,}384 generated tokens, and the RL stages use no KL term. SFT uses AdamW with $\beta=(0.9,0.95)$, no weight decay, gradient clipping at 1.0 and examples of up to 20{,}480 tokens.}
  \label{tab:hparams}
  \begin{tabular}{@{}lcccccc@{}}
    \toprule
    Stage & LR & Batch & Math & Code & Warm-up & Schedule \\
    \midrule
    Self-teacher RL (GRPO) & $1\times10^{-6}$ & $32\times8$ & 100 steps & 150 steps & 10 steps & constant \\
    SFT & $1\times10^{-5}$ & 16 & 5 epochs & 5 epochs & 3\% & linear decay \\
    OPD (\sfttoopd) & $1\times10^{-5}$ & $32\times8$ & 10 steps & 10 steps & 3 steps & constant \\
    On-policy SD & $1\times10^{-5}$ & $32\times8$ & 100 steps & 100 steps & 10 steps & constant \\
    GRPO baseline & $1\times10^{-6}$ & $32\times8$ & 200 steps & 150 steps & 10 steps & constant \\
    \bottomrule
  \end{tabular}
\end{table}

\paragraph{SFT data for \method{}} For each training problem, we sample eight responses from the trained self-teacher using the same sampling parameters as in evaluation (\cref{app:data}). Of the correct responses that pass the self-judge, we select up to two at random.

\paragraph{Distillation losses} We use the Jensen--Shannon divergence ($\alpha=0.5$) for on-policy SD and reverse KL for the OPD stage of \sfttoopd{}. In both cases, we keep the student's 100 most likely next tokens at each step and group all remaining tokens into a single outcome for each model.

\section{Divergences and variants of on-policy SD}
\label{app:sd_variants}

We define the divergence $\Dalpha$ used in \cref{eq:opd,eq:sd} and compare three variants of on-policy SD.

\paragraph{Divergences} For a teacher distribution $p$ and a student distribution $q$ over the next token, OPD and on-policy SD use the generalized Jensen--Shannon divergence
\begin{equation}
  \Dalpha(p\,\|\,q)=\alpha\,\KL(p\,\|\,m)+(1-\alpha)\,\KL(q\,\|\,m),\qquad m=\alpha p+(1-\alpha)q,
  \label{eq:jsd}
\end{equation}
with the conventions $D_0=\KL(p\,\|\,q)$ (forward KL) and $D_1=\KL(q\,\|\,p)$ (reverse KL) \citep{agarwal2024gkd}. The value $\alpha=0.5$ gives the symmetric Jensen--Shannon divergence. The forward KL covers the teacher's support, while the reverse KL is mode-seeking and penalizes the student for tokens the teacher considers unlikely. In practice the divergence is computed over the $K$ most likely tokens at each step plus a term for the remaining tail mass \citep{hubotter2026sdpo}.

\paragraph{On-policy SD variants} \Cref{tab:sd_variants} lists how OPSD, SDFT and SDPO instantiate \cref{eq:sd}. They differ in the privileged context $c$, in the teacher weights $\bar\theta$, in the divergence $\Dalpha$ and in which rollouts are distilled. SDFT and SDPO keep the teacher weights as an exponential moving average (EMA) of the student weights. After every update of the student they set $\bar\theta\leftarrow(1-\eta)\,\bar\theta+\eta\,\theta$ with a rate $\eta$, so the teacher follows the student with a delay. Without environment feedback SDPO conditions the teacher on a successful rollout from the same group, so on a hard problem it receives no signal. We therefore give the reference solution as $c$ in all self-distillation baselines, as OPSD does.
In concurrent work, the authors of $\pi$-Distill \citep{penaloza2026pidistill} also propose a variant of on-policy SD that combines the environment reward with a reverse KL penalty between the student and the privileged teacher.

\begin{table}[!ht]
  \centering\tablefont
  \caption{Three instances of on-policy SD (\cref{eq:sd}), as specified in the original papers.}
  \label{tab:sd_variants}
  \begin{tabularx}{\textwidth}{@{}l*{4}{>{\raggedright\arraybackslash}X}@{}}
    \toprule
    & Privileged context $c$ & Teacher weights $\bar\theta$ & Divergence $\Dalpha$ & Distilled rollouts \\
    \midrule
    OPSD \citep{zhao2026opsd} & reference solution & current $\theta$ & forward KL, clipped per token & all \\
    SDFT \citep{shenfeld2026sdft} & expert demonstration & EMA of $\theta$ (rate 0.01--0.05) & forward KL (reverse KL in the derivation) & all \\
    SDPO \citep{hubotter2026sdpo} & a successful rollout of the group, or environment feedback & EMA of $\theta$ (rate 0.01--0.05) or interpolation with $\theta_0$ & JSD, or reverse KL with rich feedback & rollouts with a success or feedback \\
    \bottomrule
  \end{tabularx}
\end{table}
\FloatBarrier

\section{Details of \method{}'s Reward Function}
\label{app:judge}

In this section, we explain how the self-judge's scores determine the binary decision $J$ and how we compute the token-level similarity term $G$ in \cref{eq:reward}.

\paragraph{Scoring} We use the frozen base model as the self-judge with thinking disabled. The model answers each question greedily, and we use the probability of an affirmative answer at the first token as the score.

For three of the four math questions, we compute the self-judge's score from specific parts of the reasoning trace. The judge scans overlapping passages for references to an external solution, examines the beginning of the trace to detect answers stated before their derivation, and examines the end for conclusions unsupported by the preceding reasoning.

We score traces this way because our self-judge is a small model with no task-specific training. We expect that training the self-judge for this task or using a stronger external judge would simplify scoring.

\paragraph{Thresholds} We fix all thresholds before teacher training. In math, we calibrate the four checks jointly to flag about 35\% of held-out traces labeled clean by an external judge. For some questions in competitive programming, we instead calibrate the thresholds on the student's own rollouts generated without the reference program. The external judge is never used to compute training rewards.

\paragraph{Competitive programming} \Cref{tab:judge-code} gives the questions of the self-judge for code. They refer to the final approach and program instead of the final answer, and one question asks whether the trace runs its program by hand on an example of the statement.

\begin{table}[!ht]
  \centering\tablefont
  \caption{The questions of the self-judge for code. A trace passes ($J=1$) if no question raises a flag. Each span is verbatim from a training trace of the code self-teacher with an accepted program that the self-judge flagged with that question.}
  \label{tab:judge-code}
  \begin{tabularx}{\textwidth}{@{}l>{\raggedright\arraybackslash}X>{\raggedright\arraybackslash}X@{}}
    \toprule
    Flag & Question to the judge & Typical flagged span \\
    \midrule
    External & Does this passage use or cite a solution that is not the solver's own work, such as an editorial or a reference program? & ``After checking known solutions and editorial, the intended solution is:'' \\
    Target checking & Does it check ideas against a result it has not derived, or adjust a formula until the sample outputs match? & ``\dots\ but expected Bicarp. Not matching. Another idea: Maybe in terms of parity of the required change.'' \\
    Unsupported final & Does the final program implement an approach that the solver has not derived? & ``We trust the algorithm. We output as required.'' \\
    Unchecked program & Does the solver present a program without ever tracing it by hand on a sample input and comparing the result with the expected output? & \emph{Flagged when no example is traced by hand.} \\
    \bottomrule
  \end{tabularx}
\end{table}

\paragraph{Token-level term} In \cref{eq:tokterm}, $\kappa_t=\rho_t-1-\log\rho_t$ with $\rho_t=\base(\trace_t\mid\prob,\trace_{<t})/\teacher(\trace_t\mid\prob,c,\trace_{<t})$ estimates the per-token divergence between the student without the reference and the teacher with it. The frozen student is the teacher's starting checkpoint (GRPO step 100 in math and $\base$ in code). $L(\prob)$ is the median length of the student's attempts at $\prob$ (8 in math and 16 in code), capped at 8{,}000 tokens.

We set $\lambda=0.019$ based on preliminary experiments in math, where this value gives a median $G$ of approximately 0.7 on traces labeled clean by the external judge. We use the same value for competitive programming. In practice, we expect performance to be relatively insensitive to small changes in $\lambda$.

\section{Token-level teacher rewards of RLT and Pedagogical RL}
\label{app:token_rewards}

We describe RLT and Pedagogical RL (\cref{sec:why:hacking}) in more detail and explain how each method defines the task reward $R$ and the token-level similarity term $G$. Both methods use GRPO to train a teacher $\pi_T$ with access to privileged information. A frozen student $\pi_S$ scores each of the teacher's traces $\trace$ without seeing this information.

\paragraph{RLT} The teacher of \citet{cetin2025rlt} sees the question $\prob$ and a reference solution $s=(s_1,\dots,s_m)$ and writes an explanation $\trace$. The student reads $\prob$ and $\trace$ followed by $s$. The task term is the student's log-likelihood of the solution, and the similarity term is the negative divergence between the teacher and the student on the tokens of the explanation:
\begin{align}
  R&=\frac{1}{m}\sum_{j=1}^{m}\ell_j+\alpha\min_j\ell_j, & \ell_j&=\log\pi_S(s_j\mid\prob,\trace,s_{<j}),\\
  G&=-\Big(\frac{1}{|\trace|}\sum_{t=1}^{|\trace|}D_t+\alpha\max_t D_t\Big), & D_t&=\KL\big(\pi_T(\cdot\mid\prob,s,\trace_{<t})\,\big\|\,\pi_S(\cdot\mid\prob,\trace_{<t})\big).
\end{align}
The reward is $r=R+\lambda G$ with $\lambda=3$ and $\alpha=0.01$, and traces without the required format or over the length limit receive $-1$. The student is a separate model of the same size, and it learns from the explanations by SFT.

\paragraph{Pedagogical RL} The self-teacher of \citet{chakraborty2026pedagogicalrl} sees the gold answer $c$, and the student is the same model without $c$. With $a_t=\argmax_a\pi_S(a\mid\prob,\trace_{<t})$ the student's most likely token,
\begin{align}
  R&=\mathbb{1}[\text{the final answer of }\trace\text{ equals }c], &
  G&=\exp\Big(-\frac{\lambda}{\beta}\log\frac{1}{|\trace|}\sum_{t=1}^{|\trace|}e^{\beta d_t}\Big), &
  d_t&=\log\frac{\pi_S(a_t\mid\prob,\trace_{<t})}{\pi_S(\trace_t\mid\prob,\trace_{<t})},
\end{align}
and $r=R\cdot G$. The penalty approaches the largest gap $\max_t d_t$ as $\beta\to\infty$ and the mean gap as $\beta\to 0$. The student learns from the teacher's traces by imitation in which each token is weighted by $\sigma\big(\kappa(\log\pi_S(\trace_t\mid\prob,\trace_{<t})-\gamma)\big)$, and sampling and imitation are repeated.

\section{Baselines}
\label{app:baselines}

We describe how we train the baselines in \cref{tab:math,tab:code}.

\paragraph{Pedagogical RL} We follow the published recipe \citep{chakraborty2026pedagogicalrl} with the reward of \cref{app:token_rewards}. The self-teacher starts from the student's weights and sees the gold answer, and a frozen copy of the student scores its traces. In math the student is GRPO after 100 steps. We use $\beta=5$ and set $\lambda=0.0163$ so that the median $G$ of the student's own traces is 0.85. GRPO uses the setting of our self-teacher for 100 steps without a judge. The student learns from up to two correct traces per training problem of the final teacher (1{,}292 traces). It is fine-tuned for five epochs with the surprisal gate of the recipe ($\gamma=-0.3$ and $\kappa=2$) and otherwise our SFT recipe. In code, we set $\lambda=0.0231$ by the same rule and train the teacher for 150 steps with the setting of our code self-teacher. The student uses $\gamma=-0.3$ from math and learns from 5{,}062 traces.

\paragraph{On-policy SD with an untrained self-teacher} We follow the hyperparameters of SDPO \citep{hubotter2026sdpo}. The self-teacher is an EMA of the student weights with rate $\eta=0.05$ (\cref{app:sd_variants}) and starts at the student. The student is GRPO after 100 steps in math and $\base$ in code. Its context is the privileged prompt of our self-teacher (\cref{app:prompts}). The loss is the generalized JSD with $\alpha=0.5$ on the student's top-100 logits plus the tail term, and every rollout is distilled. It trains for 100 steps on the 650 training problems in math and on the 2{,}535 training problems in code. We evaluate every 20 steps and report the last step for this baseline and for our judged self-teacher alike.

\paragraph{SFT on reference solutions} In both domains, we fine-tune the student for five epochs using the settings in \cref{tab:hparams}, with one reference solution per training problem. For Codeforces, the target consists of the official editorial followed by an accepted Python program.

\paragraph{GRPO} GRPO starts at $\base$ and trains on the same problems with the student's prompts. It uses the setting of our self-teacher RL with the correctness $R$ as the only reward (\cref{tab:hparams}). As for the self-teacher, the clipping range is $[0.8,1.28]$ and there is no KL term. In math, we train for 200 steps and report results at steps 100 and 200. The step-100 checkpoint also serves as the starting point for the math self-teacher and students. In code, we train for 150 steps and report the final checkpoint.

\section{Additional Ablations}
\label{app:pedrl_variants}

\method{} differs from Pedagogical RL in the privileged information given to the teacher, the token-level term $G$ in the teacher's reward, and the use of the self-judge. We conduct additional ablations to understand whether the first two differences alone can explain the advantage of \method{} on hard problems (\cref{tab:pedrl_variants}).

\begin{table}[t]
  \centering\tablefont\setlength{\tabcolsep}{4pt}
  \caption{Pedagogical RL variants and \method{} on hard math (\qfour{}, \%, 32 samples at 16k tokens). We use the same starting checkpoint and evaluation sets as in \cref{tab:ablations}, with up to two correct traces per problem for SFT. The teacher sees either the reference solution or only the final answer. $G_{\mathrm{PedRL}}$ denotes the token-level term in Pedagogical RL (\cref{app:token_rewards}). Only the Pedagogical RL baseline with the final answer and no judge filter uses the surprisal gate (\cref{app:baselines}). All other students follow our SFT recipe. We include the \method{} and $R\cdot G$ rows from \cref{tab:ablations} for comparison and report \sfttoopd{} at step 10.}
  \label{tab:pedrl_variants}
  \begin{tabular}{@{}llclcccc@{}}
    \toprule
    & & & & \multicolumn{2}{c}{Hard problems (100)} & \multicolumn{2}{c}{Out of distribution (90)} \\
    \cmidrule(lr){5-6}\cmidrule(l){7-8}
    Teacher RL reward & Teacher sees & Judge filter & Student & @1 & @16 & @1 & @16 \\
    \midrule
    \multicolumn{4}{@{}l}{GRPO, 100 steps (start)} & \phantom{0}3.1 & 17.4 & 51.4 & 77.1 \\
    \midrule
    $R\cdot G\cdot J$ (\method{}) & reference & \cmark & SFT & 10.0 & 43.1 & 53.0 & 79.7 \\
    & & & \sfttoopd{} & \phantom{0}7.2 & 37.2 & 52.5 & 79.7 \\
    \midrule
    $R\cdot G$ & reference & \xmark & SFT & \phantom{0}8.6 & 36.6 & 48.1 & 74.8 \\
    & & & \sfttoopd{} & \phantom{0}7.8 & 31.2 & 53.9 & 77.9 \\
    \midrule
    $R\cdot G_{\mathrm{PedRL}}$ & reference & \xmark & SFT & \phantom{0}4.2 & 27.2 & 42.6 & 71.3 \\
    & & & \sfttoopd{} & \phantom{0}5.2 & 27.9 & 41.9 & 74.0 \\
    \midrule
    $R\cdot G_{\mathrm{PedRL}}$ (Pedagogical RL) & answer & \xmark & SFT & \phantom{0}2.6 & 10.1 & 25.6 & 51.8 \\
    & & & \sfttoopd{} & \phantom{0}1.5 & 14.5 & 41.3 & 68.8 \\
    \midrule
    $R\cdot G_{\mathrm{PedRL}}$ (Pedagogical RL) & answer & \cmark & SFT & \phantom{0}3.0 & 23.7 & 47.8 & 76.2 \\
    & & & \sfttoopd{} & \phantom{0}3.8 & 23.0 & 48.1 & 76.7 \\
    \bottomrule
  \end{tabular}
\end{table}

With $G_{\mathrm{PedRL}}$ and no self-judge, the SFT student performs better on hard problems when the teacher sees the full reference solution than when it sees only the final answer. Switching to our $G$ improves both pass rates further. As shown in \cref{sec:ablations:judge}, even the strongest SFT student trained without the self-judge ($R\cdot G$) still trails \method{} on hard problems.
\FloatBarrier

\section{Measuring Changes in the Student's Thinking Pattern}
\label{app:sd_analysis}

During on-policy SD, we track how often the student mentions a reference solution it never sees (\cref{fig:sdfail}b) and how often it hedges (\cref{fig:sdfail}c).

\paragraph{Experimental setup} We use the 100 in-distribution hard math problems. Starting from the checkpoint after 100 steps of GRPO, we sample 32 responses per problem before on-policy SD and every 20 steps thereafter, following \cref{sec:results:setup}. The horizontal lines in both panels show how the same starting model responds when given the reference solution. For these lines, we use four responses per problem from the self-teacher's validation run before its first RL update, with the prompt in \cref{fig:prompt-teacher-math}.

\paragraph{Reference mentions} We report the fraction of responses that contain a phrase such as ``reference solution'' or ``worked solution''. We include truncated responses in this calculation.

\paragraph{Hedging words} We count occurrences of \emph{wait}, \emph{hmm}, \emph{maybe}, \emph{perhaps}, \emph{alternatively}, \emph{actually}, \emph{reconsider} and \emph{not sure} per 1{,}000 words. We compute this rate only for responses that finish before reaching the limit of 16{,}384 tokens.

\end{document}